\pdfoutput=1
\documentclass[11pt,a4paper]{article}
\usepackage[T1]{fontenc}
\usepackage[utf8]{inputenc}
\usepackage{lmodern}
\usepackage[a4paper,margin=2.3cm]{geometry}
\usepackage{graphicx}
\usepackage[table]{xcolor}
\usepackage{array,multirow}
\usepackage{caption}
\usepackage{hyperref}
\usepackage{url}
\definecolor{tablehead}{gray}{0.88}
\newcolumntype{L}[1]{>{\raggedright\arraybackslash}p{#1}}
\newcolumntype{C}[1]{>{\centering\arraybackslash}p{#1}}
\renewcommand{\arraystretch}{1.22}
\newcommand{\hdr}{\rowcolor{tablehead}\bfseries}
\newcommand{\px}{px\textsuperscript{2}}
\let\origunderscore\_
\renewcommand{\_}{\origunderscore\allowbreak}
\newif\ifmaskfixed
\maskfixedfalse
\newcommand{\zenodoDOI}{10.5281/zenodo.22071809}
\newcommand{\zenodoVersion}{1.0.0}
\newcommand{\zenodoLink}{{\edef\zenodotmp{https://doi.org/\zenodoDOI}\expandafter\url\expandafter{\zenodotmp}}}
\newcommand{\fixedUAVmean}{0.00016}
\newcommand{\fixedUAVmax}{0.016995}
\newcommand{\fixedPooledXOR}{8,960}

\newcommand{\safegraphic}[2][]{\IfFileExists{#2}{\includegraphics[#1]{#2}}{\fbox{\parbox{0.8\linewidth}{\centering\textbf{[missing figure file: \detokenize{#2}]}}}}}
\begin{document}

\begin{center}
{\LARGE\bfseries AerialYield-T2M: A Dual-Modality Greenhouse Tomato Dataset with Six-Stage Ripeness Masks and Fruit Counts \par}

\vspace{8pt}

Afeefa Azam\textsuperscript{1},
Iyyakutti Iyappan Ganapathi\textsuperscript{1},
Muhammad Owais\textsuperscript{2},
Bilal Boukoftane\textsuperscript{4,5},
Irfan Hussain\textsuperscript{2},
Yusra Abdulrahman\textsuperscript{1,3}\par

\vspace{4pt}

{\small
\textsuperscript{1}Department of Aerospace Engineering, Khalifa University of Science and Technology, Abu Dhabi, United Arab Emirates.\par

\textsuperscript{2}Khalifa University Center for Autonomous Robotic Systems (KU-CARS), Khalifa University, Abu Dhabi, United Arab Emirates.\par

\textsuperscript{3}Advanced Research and Innovation Center (ARIC), Khalifa University, Abu Dhabi, United Arab Emirates.\par

\textsuperscript{4}Innovation Oasis, Silal Food and Technology LLC, Abu Dhabi, United Arab Emirates.\par

\textsuperscript{5}UCAM Universidad Cat\'olica San Antonio de Murcia, Murcia, Spain.\par

\vspace{2pt}

Corresponding author: Yusra Abdulrahman (yusra.abdulrahman@ku.ac.ae)\par
}
\end{center}


\section*{Abstract}

Ripeness assessment of greenhouse tomatoes is difficult because fruit are occluded, illumination varies, apparent size changes with viewing distance and several maturity stages share one truss. We present AerialYield-T2M, a real-world RGB dataset of 677 frames from a commercial greenhouse: 535 close-range smartphone frames and 142 unmanned aerial vehicle (UAV) frames. The images contain 14,303 manually annotated tomato instances in six ripeness stages (Green, Breakers, Turning, Pink, Light Red and Red), of which 14,190 meet the area criterion used for geometry-dependent products. The release provides polygons, class-specific, semantic and overall-fruit masks, bounding boxes, classification crops, image-level visible-fruit counts and acquisition metadata, so that classification, segmentation, detection and counting can be studied on the same images. A block-grouped training/validation/test split (477/105/95 images), annotation and file-integrity checks and repeated-run reference baselines for all four tasks are included, together with held-out-session and cross-modality tests that show the effect of acquisition shift. The data are openly available on Zenodo under a CC BY 4.0 licence.

\section*{Background \& Summary}

Visual assessment is central to tomato harvesting, grading and greenhouse scouting. These activities involve locating fruit, distinguishing maturity stages and counting visible tomatoes. In a commercial greenhouse, however, fruit can be partially hidden by leaves, stems or other tomatoes, and multiple maturity stages can occur within the same truss. Changes in illumination and differences in apparent fruit size add to the difficulty of recognizing ripeness and locating individual fruit. These conditions motivate image resources that provide fruit-level annotations for evaluating perception methods under real greenhouse conditions \cite{ref1,ref2}.

Different perception tasks require different forms of ground truth. Ripeness classification uses labelled fruit examples, while segmentation and detection require information about fruit regions or locations. Image-level counts support the evaluation of visible-fruit counting. Providing these annotation products for the same image collection allows researchers to investigate several related tasks using a consistent set of images and labels.

Existing tomato image resources address useful but different parts of this problem (Table~\ref{tab:related}). KUTomaData supports maturity recognition from mobile imagery using three maturity categories \cite{ref2}. Other releases focus on object detection under complex plant-factory lighting \cite{ref3}, field-scale maturity and quality recognition \cite{ref4}, or bounding-box and instance annotation of tomatoes grouped by size and three ripeness categories \cite{ref17}. A long-horizon tomato cultivation dataset combines imagery with environmental and agronomic measurements \cite{ref5}. Recent greenhouse ripeness studies commonly use three maturity classes and emphasize real-time detection or instance segmentation \cite{ref6,ref7}. Beyond tomato, benchmark resources for other densely fruited crops, such as blueberry, address related fruit detection and localization challenges under heavy occlusion \cite{ref8}.

Other greenhouse resources and studies illustrate the range of acquisition and labelling approaches used for tomato perception. AgRobTomato contains mobile-robot images annotated with bounding boxes for four ripeness classes \cite{ref19}, and Moreira et al. evaluated tomato detection and ripeness classification using greenhouse images \cite{ref20}. Wei et al. developed an instance-segmentation approach using a greenhouse tomato dataset with six categories formed by combining two fruit-size groups and three maturity levels \cite{ref21}. Other studies have investigated maturity detection using four ripeness stages \cite{ref22,ref23} and multi-object detection in complex scenes \cite{ref24}.

Research has also addressed fruit detection and segmentation across ripeness stages \cite{ref25}, small-fruit detection and counting under occlusion \cite{ref26}, and tomato counting across consecutive frames \cite{ref27}. Other work has examined greenhouse fruit monitoring with controlled illumination \cite{ref28}, tomato detection under varying illumination \cite{ref29}, and the joint detection of tomatoes and segmentation of plant structures \cite{ref30}. Together, these studies highlight the range of perception tasks, acquisition conditions and labelling schemes considered in greenhouse tomato research.

\begin{table}[!t]
\centering
\caption{Public fruit image datasets related to this work. Values were taken from the cited publications and repository pages; ``not stated'' means the information was not found there. Datasets \cite{ref4,ref5} are described in the text.}
\label{tab:related}
\footnotesize
\setlength{\tabcolsep}{3pt}
\begin{tabular}{|L{2.1cm}|L{1.5cm}|L{2.9cm}|L{2.3cm}|L{2.3cm}|L{2.1cm}|L{1.6cm}|}
\hline
\hdr \textbf{Dataset} & \textbf{Images} & \textbf{Classes} & \textbf{Annotation} & \textbf{Platform} & \textbf{Resolution} & \textbf{Licence} \\
\hline
KUTomaData \cite{ref2} & About 700 & 3 ripeness categories (red surface share: $\geq$90\%, 30--89\%, $<$30\%) & Manual annotation (MATLAB tool); semantic-segmentation ground truth & Mobile phone cameras, greenhouses & Not stated & Not stated \\
\hline
Plant-factory tomatoes \cite{ref3} & 520 & 2 (green, red); 9,112 instances & Bounding boxes (Pascal VOC, YOLO) & Not specified; artificial-light plant factory & 6000$\times$4000 and 4032$\times$3024 & Not stated on repository page \\
\hline
Laboro Tomato \cite{ref17} & 804 & 6 (normal and cherry size groups $\times$ 3 ripeness stages) & Bounding boxes and pixel-level instance-segmentation masks & Two cameras (models not named) & 3024$\times$4032 and 3120$\times$4160 & CC BY-NC-SA 4.0 \\
\hline
AgriVision, blueberry \cite{ref8} & 1,195 annotated images (51,145 berries), 141,453 video frames and 10,000 synthetic images & No ripeness classes (berry foreground masks) & Manual polygon masks (images); model-inferred masks (video frames); synthetic masks & Four smartphones, commercial greenhouse & 3024$\times$4032 to 4000$\times$6000 & Article: CC BY-NC-ND 4.0 \\
\hline
\textbf{AerialYield-T2M (Proposed)} & 677 (14,303 annotations) & 6 ripeness stages & Polygons, class, semantic and overall masks, boxes, counts & Smartphone and UAV, commercial greenhouse & 7680$\times$4320, 4320$\times$7680 and 1280$\times$720 & CC BY 4.0 \\
\hline
\end{tabular}
\end{table}

These resources differ in their acquisition settings, class definitions and annotation products. Public datasets that combine close-range and wider-view greenhouse imagery with six-stage ripeness masks, instance geometry and task-ready metadata remain limited. A resource with these features can support both fruit-level perception tasks and the examination of performance across acquisition sources. Compared with the datasets in Table~\ref{tab:related}, which mostly use two to four maturity classes and a single imaging platform, AerialYield-T2M provides six ripeness stages annotated from both close-range and UAV views, with masks, boxes, crops and counts derived from the same polygons. The intermediate stages (Breakers, Turning and Pink) are those that determine when fruit is picked, and the stage at picking affects final flavour and quality \cite{ref31}. UAV views support row-level monitoring of how much fruit is approaching harvest, while close-range views support fruit-level picking decisions by harvesting robots or grading systems.

\begin{figure}[!htbp]
 \centering
 \includegraphics[width=0.9\textwidth]{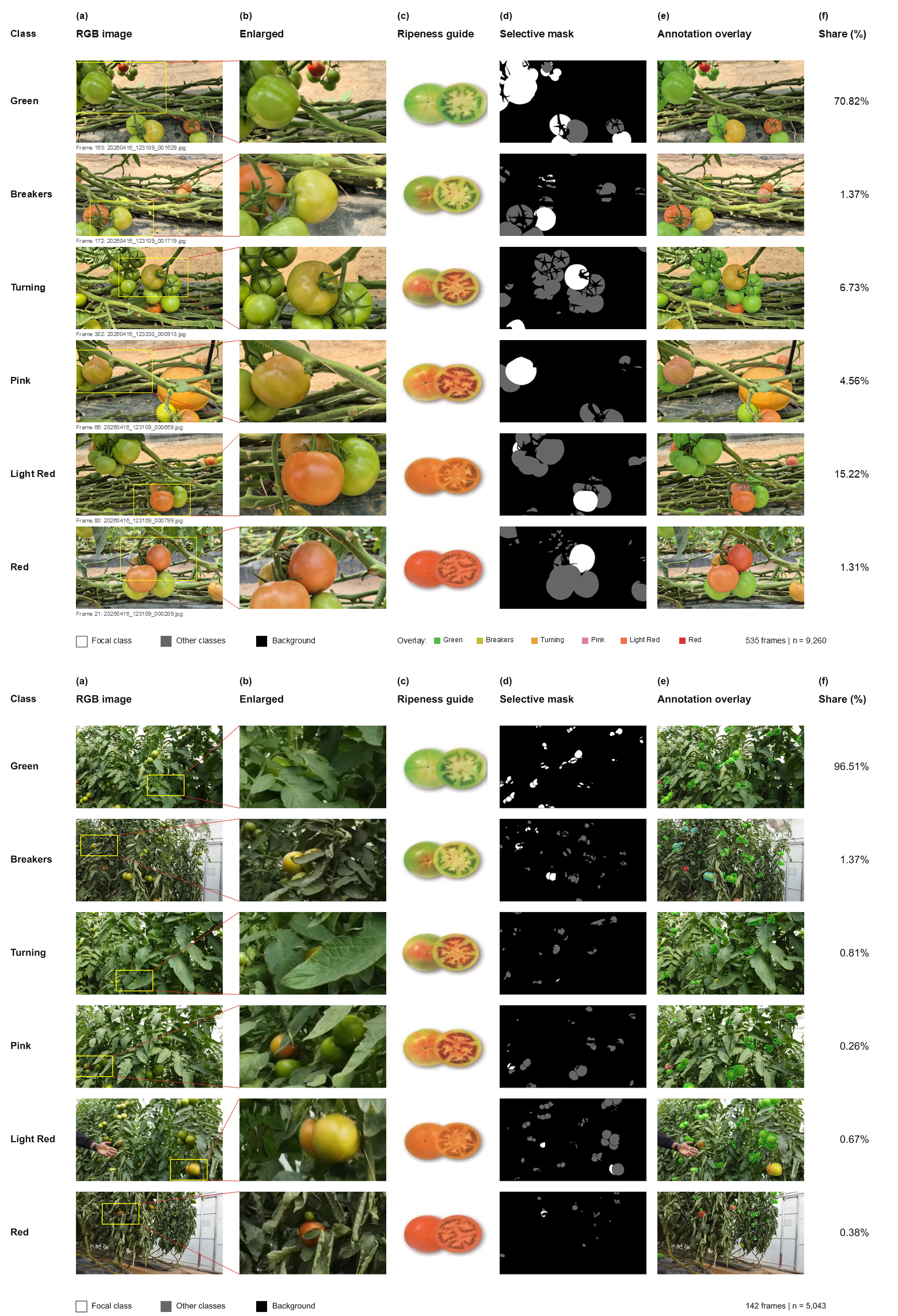}
 \caption{Six-stage ripeness annotation examples. Top block: mobile subset (535 selected key frames, 9,260 annotations). Bottom block: UAV subset (142 selected key frames, 5,043 raw annotations). In each block the columns show (a) RGB images, (b) enlarged regions, (c) ripeness guide images, (d) class-specific masks (focal class white, other classes grey, background black), (e) annotation overlays and (f) raw class shares. Yellow boxes and red connectors locate the zoomed regions. Class shares are calculated before the area filter and include repeated observations of fruit across frames.}
 \label{fig:examples}
\end{figure}

AerialYield-T2M addresses this gap by pairing close-range mobile and unmanned aerial vehicle (UAV) video frames with a six-stage ripeness taxonomy: Green, Breakers, Turning, Pink, Light Red and Red. The stage names follow the USDA colour classification \cite{ref14}, while the operational thresholds used for annotation follow the Silal Quality Standard Guide for Tomato. The two sources provide different views of the crop: close-range frames preserve fruit colour and boundary detail, whereas UAV frames introduce smaller apparent fruit size and broader canopy context. Representative annotated examples from both sources are shown in Figure~\ref{fig:examples}.

The released corpus contains 677 RGB images, comprising 535 close-range mobile frames and 142 UAV frames. The images contain 14,303 manually annotated visible-fruit instances, of which 14,190 are retained after area filtering for geometry-dependent products. The release provides class-specific binary masks, semantic maps, overall-fruit masks, polygons, bounding boxes, classification crops, image-level visible-fruit counts and acquisition metadata. These products support ripeness classification, semantic segmentation, object detection and counting within the same dataset.

To support reproducible evaluation, the release includes a predefined training, validation and test split of 477, 105 and 95 images, respectively, together with annotation and release checks and reference baselines for the four tasks. Additional analyses examine performance across acquisition sessions and imaging modalities. These analyses are intended to expose sensitivity to changes in the data; they do not establish that a model trained on one acquisition source will automatically generalize to another.

The dataset also has boundaries that are important for its use. Because the same fruit can appear in several video frames and no cross-frame identity tracking was performed, the annotations represent visible-fruit observations rather than a known number of unique physical tomatoes. The project name AerialYield refers to the broader research programme; this release provides visible-fruit counts rather than harvested mass, plot-level production or area-normalized yield. The two imaging sources also differ in resolution, fruit scale and class composition, so comparisons between them should be interpreted as domain-shift analyses rather than controlled comparisons of viewpoint alone.

\section*{Methods}
\subsection*{Image acquisition}
Video data were collected in a commercial indoor greenhouse at Innovation Oasis (IO), Silal, Al Ain Farms, UAE. The tomato plants were grown in growing bags arranged along planting rows and supported vertically by overhead strings; as the plants grew, older stem sections were lowered and positioned along the rows. The plants were in the fruiting stage, with tomatoes at different stages of ripeness. Close-range videos were recorded with a Samsung Galaxy S25 FE on 16 April 2026, and UAV videos were captured with a DJI Mini 2 SE on 29 January 2026. Three mobile recordings and two UAV recordings were used. The DJI Mini 2 SE is a 246~g quadcopter with a 1/2.3-inch, 12~MP CMOS sensor, an 83$^{\circ}$ field-of-view f/2.8 lens and a three-axis mechanical gimbal (manufacturer specifications). The UAV recordings were made indoors at approximately 13:00 local time, under supervision and with permission from the greenhouse management. The UAV frames were extracted from two DJI Fly video files at 1280 $\times$ 720 pixels and 30 frames per second, encoded with H.264 at approximately 6.3 Mbps; the released UAV images retain the resolution of these source files.

\begin{figure}[!ht]
 \centering
  \includegraphics[width=0.99\textwidth]{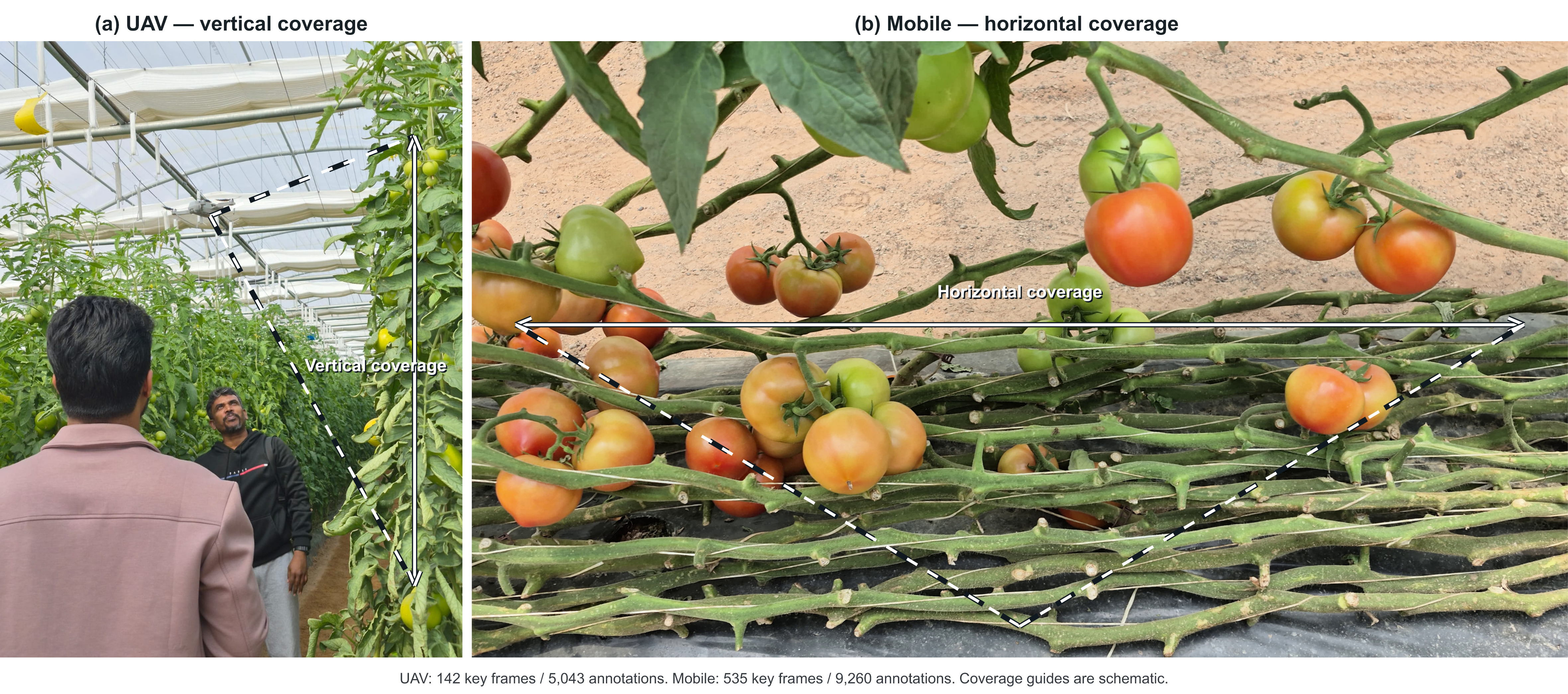}
   \caption{Complementary acquisition coverage: (a) a UAV flight photograph illustrating vertical canopy coverage and (b) a mobile video frame illustrating horizontal close-range coverage. Coverage lines are schematic, not calibrated field-of-view or area measurements. The UAV subset contains 142 key frames and 5,043 raw annotated instances (35.51 per frame); the mobile subset contains 535 key frames and 9,260 instances (17.31 per frame). Repeated observations of the same fruit may occur across frames.}
   \label{fig:coverage}
\end{figure}

The three mobile recordings contain 9,965 native video frames and the two UAV recordings contain 10,024 frames, giving 19,989 native frames across the five recordings (counted from the MP4 video-track metadata). Frames were extracted and saved as JPEG images during preprocessing; approximately 5,600 mobile and 852 UAV frames were reported as saved at this stage. These images were reviewed manually to remove blurry frames and to reduce overlap between consecutive views, which left 677 key frames for annotation: 535 mobile and 142 UAV frames. The frame numbers in the released filenames show that consecutive close-range key frames are typically 10 frame numbers apart (median interval 10) and UAV key frames 50 apart (median interval 50; per-session values are given under Technical Validation). The mobile subset contains 363 landscape images at 7680 $\times$ 4320 pixels and 172 portrait images at 4320 $\times$ 7680 pixels; the UAV images are 1280 $\times$ 720 pixels. Figure~\ref{fig:coverage} illustrates the complementary close-range and canopy coverage of the two sources.
Table~\ref{tab:collection_protocol} summarizes the data collection,
frame selection and annotation protocol.

\begin{table}[!t]
\centering
\caption{Summary of the data collection and annotation protocol for AerialYield-T2M.}
\label{tab:collection_protocol}
\small
\setlength{\tabcolsep}{5pt}
\begin{tabular}{|L{3.5cm}|L{11.2cm}|}
\hline
\hdr \textbf{Procedure or condition} & \textbf{Details} \\
\hline

Collection site and crop &
Commercial indoor greenhouse at Silal IO, Al Ain Farms, UAE. Tomato plants were grown in bags along rows and supported vertically by overhead strings. Plants were at the fruiting stage, with tomatoes at different ripeness stages. \\
\hline

Acquisition platforms and dates &
Close-range mobile videos were recorded using a Samsung Galaxy S25 FE on 16 April 2026. UAV videos were recorded using a DJI Mini 2 SE on 29 January 2026. \\
\hline

Recording sessions and conditions &
Three mobile recordings and two UAV recordings were used. UAV recording took place indoors at approximately 13:00 local time, under supervision and with permission from greenhouse management. \\
\hline

Source recordings &
The three mobile recordings contained 9,965 native video frames, and the two UAV recordings contained 10,024, for a total of 19,989 frames, as counted from video-track metadata. \\
\hline

Frame extraction and selection &
Approximately 5,600 mobile and 852 UAV frames were reported as saved during preprocessing. Frames were manually reviewed to remove blurry images and reduce overlap between consecutive views. The resulting dataset contains 535 mobile and 142 UAV key frames. \\
\hline

Released image resolution &
Mobile frames comprise 363 landscape images at 7680 $\times$ 4320 pixels and 172 portrait images at 4320 $\times$ 7680 pixels. UAV frames are 1280 $\times$ 720 pixels. \\
\hline

Fruit annotation &
Trained annotators manually outlined visible tomatoes in CVAT and assigned one of six ripeness stages using the Silal Quality Standard Guide for Tomato. Partially occluded or boundary-truncated fruit were annotated using only their visible regions. \\
\hline

Quality control &
A sample set was annotated and reviewed before full production. Completed annotations were reviewed by a separate quality-control team, and approximately 10--20\% of the data was reviewed by a Silal agronomist. No numerical agreement statistic was computed. \\
\hline

Annotation products and filtering &
The 677 images contain 14,303 raw visible-fruit annotations. Area filtering retained 14,190 instances for geometry-dependent products. Image-level counting targets retain all raw annotations. \\
\hline

Dataset partitioning &
Images were assigned to block-grouped training, validation and test partitions containing 477, 105 and 95 images, respectively. \\
\hline
\end{tabular}
\end{table}

\subsection*{Data collection and modelling workflow}
The 677 key frames were annotated manually in CVAT \cite{ref13}, where visible tomatoes were traced and assigned one of six ripeness stages, producing 14,303 raw annotations. The reviewed annotations were then used to prepare masks, bounding boxes, classification crops and image-level fruit counts. Area filtering retained 14,190 instances for geometry-dependent products, while counting retained all raw annotations. The images were assigned to block-grouped training, validation and test partitions containing 477, 105 and 95 images, respectively. The prepared data supported classification and counting with ConvNeXtV2-T \cite{ref9}, segmentation with ConvNeXtV2-T/FPN \cite{ref9,ref10} and detection with Faster R-CNN \cite{ref10,ref11,ref15}. Models were trained on the training partition, selected using the validation partition and evaluated on the test partition.

\subsection*{Ripeness taxonomy}
\begin{figure}[h!]
 \centering
  \includegraphics[width=0.9\textwidth]{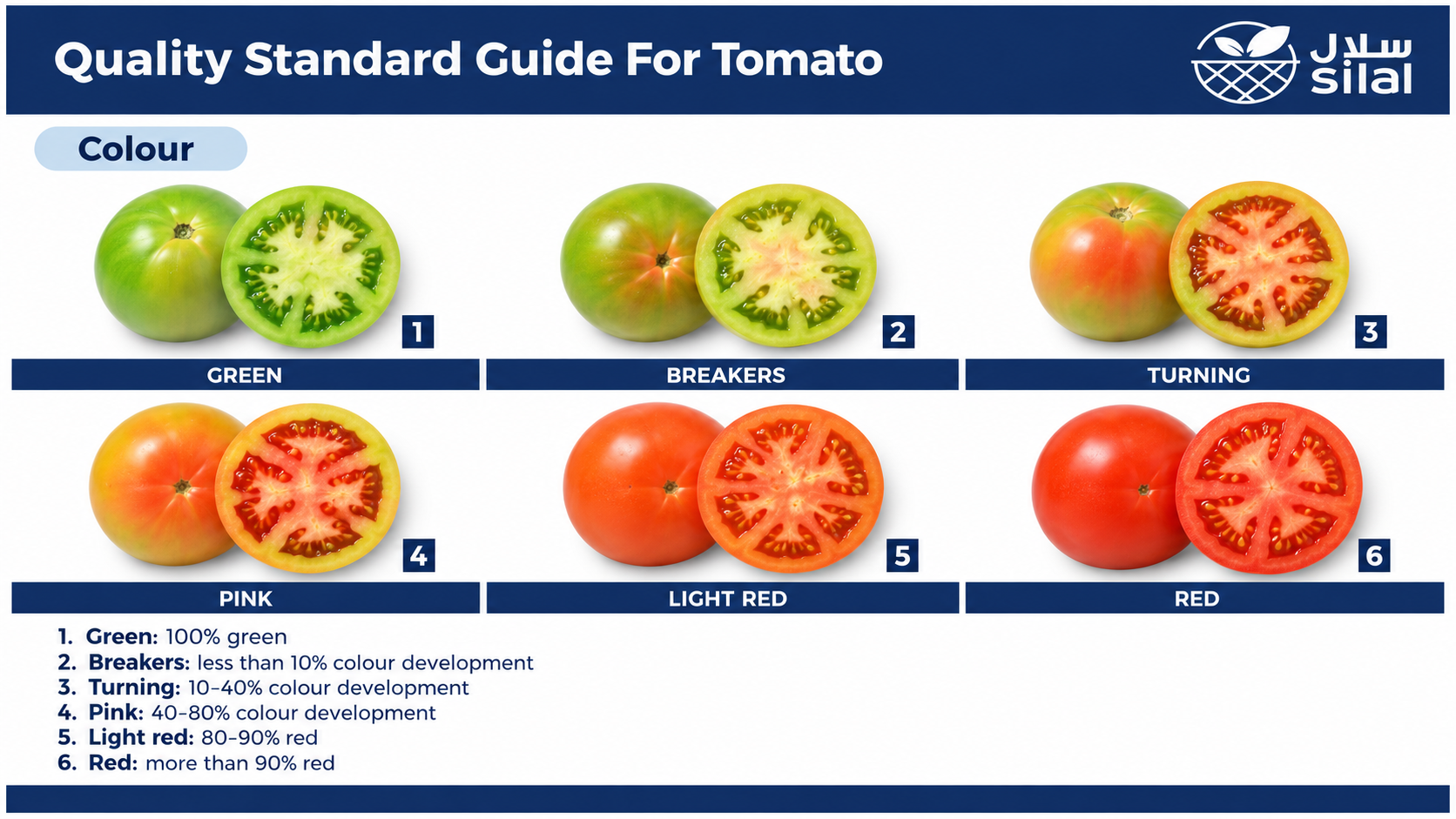}
   \caption{Silal Quality Standard Guide for Tomato used as the visual reference for the six ripeness stages. Reproduced with permission from Silal Food and Technology LLC.}
   \label{fig:guide}
\end{figure}

Annotations follow the Silal Quality Standard Guide for Tomato (Figure~\ref{fig:guide}). The six named visual stages Green, Breakers, Turning, Pink, Light Red and Red are also recognized in the USDA colour classification for mature tomatoes of red-fleshed varieties \cite{ref14}. The operational thresholds used here follow the Silal guide (Table~\ref{tab:labels}); the USDA reference supports the six-stage nomenclature, but its percentage boundaries differ and were not substituted for the dataset's annotation criteria. The guide uses colour-development wording through Pink and red-coverage wording for Light Red and Red. These percentages are visual criteria for annotation, not values computed from image pixels. Semantic foreground labels and JSON/Faster R-CNN category identifiers are 1--6 in this order; classification and YOLO class indices are 0--5.

\begin{table}[!htbp]
\centering
\caption{Ripeness-stage labels, operational definitions and release mask colours.}\label{tab:labels}
\small
\begin{tabular}{|C{1.8cm}|C{2.8cm}|C{4.6cm}|C{3cm}|}
\hline
\hdr \textbf{Label ID} & \textbf{Class} & \textbf{Operational definition} & \textbf{Mask colour} \\
\hline
1 & Green & 100\% green & \#40A02B \\
\hline
2 & Breakers & $<$10\% colour development & \#B0C43C \\
\hline
3 & Turning & 10--40\% colour development & \#E6AF3C \\
\hline
4 & Pink & 40--80\% colour development & \#E97A96 \\
\hline
5 & Light Red & 80--90\% red & \#DB5A46 \\
\hline
6 & Red & $>$90\% red & \#B91E1E \\
\hline
\end{tabular}
\end{table}

\subsection*{Annotation products and quality control}
Annotations were created manually in an offline deployment of CVAT \cite{ref13}. The dataset was divided into batches and assigned to trained annotators who followed the annotation guidelines for the six ripeness stages. A sample set was annotated and reviewed before full production, and the feedback was incorporated into the remaining batches. The completed annotations were reviewed by a separate quality-control team, with corrections made where necessary. A subset of the annotated images, approximately 10--20\% of the data, was also reviewed by a Silal agronomist, who checked the ripeness labels against the Silal Quality Standard Guide for Tomato and confirmed their consistency with the guidelines. The revised annotations underwent final checks before delivery. These review steps were quality-control checks; no numerical agreement statistic was computed.

Each visible tomato was outlined with a polygon and assigned one of the six ripeness stages according to its visible colour. For tomatoes partly covered by leaves or cut off at image boundaries, only the visible fruit region was annotated. Leaves, stems and other non-fruit structures were excluded from the polygons. Each annotation is stored as a single polygon component; the guidelines did not prescribe a separate rule for fruit whose visible region is divided by foliage. Fruit size, shape, surface defects, shadows and lighting variations were not used to determine ripeness. Tomatoes were annotated regardless of whether they were attached to the plant or lying on the ground. No automatic pre-labelling or model-generated annotations were used. The released instance products derive from the reviewed annotation polygons; connected-component measurements from masks were used only for quality-control diagnostics and do not redefine instance ground truth.

\subsection*{Preprocessing and release generation}
Release preparation used the selected RGB images, reviewed polygon annotations, six class-specific masks and overall-fruit masks. Images were loaded as RGB with EXIF-aware handling; no orientation tags were present in the 677 JPEGs, so this step did not rotate or mirror them. Image--mask dimensions were checked. For mask processing, grayscale values greater than 127 were treated as foreground. The release retains six binary class masks and one overall-fruit mask per image as lossless PNG files. Semantic maps were generated from the class masks using 0 for background and 1--6 for Green, Breakers, Turning, Pink, Light Red and Red. At overlapping pixels the later class in this fixed order overwrote the earlier assignment, which gives one reproducible label per pixel; no 255 ignore label was used, and the class order does not imply biological priority.

Instance geometry was taken from the reviewed annotation polygons and their stored bounding boxes and areas. Annotations with a stored (JSON) area below 64~\px{} were excluded from instance records, classification crops and detection exports; annotations of exactly 64~\px{} were retained. This left 14,190 released instances from 14,303 raw annotations. The 64~\px{} threshold was retained as a fixed preprocessing setting and was not selected through threshold optimization. It excluded 113 UAV annotations (111 Green and 2 Turning), 2.24\% of the UAV annotations, and no mobile annotations. Because the threshold is defined in absolute pixels, its relative effect differs between the two image resolutions. The area filter did not remove pixels from the class or semantic masks, and image-level counting retained every raw annotation through the per-image Total field.

Classification crops were generated from rounded source bounding boxes, padded on each side by 18\% of the corresponding box dimension (at least one pixel) and clipped to the image boundary. Small crops were expanded towards a minimum width and height of 20 pixels, subject to image boundaries. Top trimming was disabled, and crops were saved as JPEG at quality 94. Frames were assigned to the block-grouped split described below, and their instances and crops inherited the parent-image partition. Image, instance and crop manifests, split-membership files and JSON/YOLO detection exports were then written. A separate validation pass computed SHA-256 image hashes and additional integrity and image-quality statistics.

\subsection*{Benchmark input preprocessing}
The reference tasks used separate input transforms: classification \cite{ref9} used 224 $\times$ 224 crops, segmentation \cite{ref9,ref10} used 512 $\times$ 512 images, and counting \cite{ref9} used 384 $\times$ 384 images. RGB inputs were resized with bilinear interpolation and normalized with ImageNet statistics; semantic masks were resized with nearest-neighbour interpolation to preserve integer labels. These operations were applied to all partitions, whereas random augmentation was restricted to training. Classification training applied horizontal flipping with probability 0.5, rotation between $-15^\circ$ and $+15^\circ$, brightness/contrast/saturation factors between 0.85 and 1.15, and hue adjustment between $-0.02$ and $+0.02$. Segmentation and counting training applied horizontal flipping with probability 0.5 and brightness/contrast/saturation factors between 0.90 and 1.10, without hue jitter; segmentation images and masks were flipped together.

For detection \cite{ref10,ref11,ref15}, the dataset loader first resized every RGB image to 768 $\times$ 768 pixels with bilinear interpolation and scaled the bounding boxes with separate horizontal and vertical factors so that they remain consistent with the resized image. Training also used horizontal flipping with probability 0.5. The torchvision Faster R-CNN ResNet-50 FPN v2 transform then applied its internal uniform resize (min\_size=800, max\_size=1333) and normalization \cite{ref15}, which adds no further distortion. The initial square resize, however, changes the aspect ratio of every image (all source images are 16:9 or 9:16). No aspect-preserving variant was evaluated, so this preprocessing should not be regarded as optimized or geometry-preserving; it is a methodological limitation of the detection baseline. Validation and test inputs used resizing and normalization without random augmentation.

\subsection*{Recommended data split}
Because both sources are video derived, neighbouring frames can be visually similar. The recommended split first groups images into fixed-width blocks of 300 frame numbers within each parsed acquisition session. Complete blocks, rather than individual frames, are assigned to a single partition using seed 42. The resulting split contains 477 training, 105 validation and 95 test images (70.46\%, 15.51\% and 14.03\% of the release). For the 30 frames-per-second UAV recordings, 300 frame numbers correspond to approximately 10 seconds of video.

The release contains 50 frame-number blocks, and no block is shared across partitions. The 300-frame width was a fixed grouping convention; no empirical optimization or temporal-independence guarantee was established. Among 672 consecutive same-session image pairs, 27 (4.02\%) cross a partition boundary, always at a block boundary. Frames on either side of such a boundary are visually similar, so residual temporal similarity between partitions remains possible. Acquisition sessions themselves are not held out: all five sessions contribute images to more than one partition, and only two sessions, one per modality, contribute test images (per-session membership is tabulated under Technical Validation). The supplied split should therefore be described as block-grouped within sessions rather than session-held-out. Whole-session, one held-out close-range session and cross-modality experiments are reported as sensitivity analyses in Technical Validation.

\subsection*{Ethics statement}
The dataset contains greenhouse tomato imagery and fruit annotations. Research personnel appear incidentally in the acquisition imagery, and the identifiable research-team member shown in the contextual photograph in Figure~\ref{fig:coverage}(a) provided consent for the use and public release of that image. The photograph is a contextual illustration and is separate from the 677-image annotated benchmark. The dataset includes no human-subject measurements or animal-subject data.

\section*{Data Records}
The dataset is available from Zenodo (version \zenodoVersion, DOI \zenodoLink{}) \cite{ref18}. The record contains the following files: \texttt{dataset\_images.zip} (RGB images), \texttt{dataset\_masks\_binary.zip} (six class-specific binary mask sets), \texttt{dataset\_masks\_semantic.zip} (semantic ripeness masks), \texttt{dataset\_masks\_overall.zip} (overall-fruit masks), \texttt{dataset\_detection\_coco.zip} and \texttt{dataset\_detection\_yolo.zip} (JSON and YOLO detection annotations), \texttt{metadata.zip} (image, instance and crop metadata), \texttt{splits.zip} (train, validation and test membership), \texttt{reports.zip} (dataset validation reports), \texttt{figures.zip} (dataset figures and inspection visuals), \texttt{README.md}, \texttt{LICENSE} and \texttt{checksums.sha256}. The main entry point is \texttt{metadata/image\_manifest.csv}, which records image identifiers, filenames, source modality, split assignment, geometry, raw per-class counts, the raw visible-fruit Total used for image-level counting and audit fields. SHA-256 hashes are supplied in \texttt{checksums.sha256}. \texttt{metadata/instances.csv} records the 14,190 geometry-filtered instances, and \texttt{metadata/classification\_crops.csv} lists the filtered crop products used for classification. The construction of the two subsets is summarised in Table~\ref{tab:construction}.

\begin{table}[!htbp]
\centering
\caption{Dataset construction and annotation for the mobile and UAV subsets. Source-video frames are counted from MP4 video-track metadata.}\label{tab:construction}
\footnotesize
\begin{tabular}{|L{4.2cm}|C{2.3cm}|C{2.3cm}|L{5.6cm}|}
\hline
\hdr \textbf{Dataset component} & \textbf{Mobile} & \textbf{UAV} & \textbf{Description} \\
\hline
Contributing source videos & 3 & 2 & Videos represented in the annotated release. \\
\hline
Frames in source videos & 9,965 & 10,024 & All native video frames in the contributing recordings. \\
\hline
Saved JPEG frames (approx.) & 5,600 & 852 & Intermediate extracted-image pool before manual screening. \\
\hline
Selected key frames & 535 & 142 & RGB frames retained for manual annotation. \\
\hline
Raw annotated tomato instances & 9,260 & 5,043 & Visible-fruit annotations; include repeated observations across images. \\
\hline
Released instances & 9,260 & 4,930 & Geometry-dependent products after the stored area $\geq$64~\px{} filter. \\
\hline
Ripeness categories & 6 & 6 & Six visual ripeness stages, from Green to Red. \\
\hline
Released image resolution & 7680 $\times$ 4320 or 4320 $\times$ 7680 & 1280 $\times$ 720 & 363 landscape and 172 portrait mobile frames; 142 UAV frames. \\
\hline
\end{tabular}
\end{table}

\begin{table}[!htbp]
\centering
\caption{Ripeness-class counts by source and partition. Class columns are raw annotated instances (all 14,303 source annotations, before the geometry filter), which are the visible-fruit counting targets; the last column is the geometry-filtered population used for classification and detection. Shares are percentages of the raw (or, for the last row, released) total of the corresponding source.}\label{tab:classes}
\scriptsize
\setlength{\tabcolsep}{3.5pt}
\begin{tabular}{|l|l|r|r|r|r|r|r|r|r|r|}
\hline
\hdr \textbf{Source} & \textbf{Partition} & \textbf{Images} & \textbf{Green} & \textbf{Breakers} & \textbf{Turning} & \textbf{Pink} & \textbf{Light Red} & \textbf{Red} & \textbf{Raw total} & \textbf{Released} \\
\hline
Mobile & Train & 385 & 4,876 & 92 & 398 & 314 & 1,098 & 95 & 6,873 & 6,873 \\
Mobile & Validation & 90 & 923 & 35 & 153 & 57 & 188 & 18 & 1,374 & 1,374 \\
Mobile & Test & 60 & 759 & 0 & 72 & 51 & 123 & 8 & 1,013 & 1,013 \\
\textbf{Mobile} & \textbf{Total} & \textbf{535} & \textbf{6,558} & \textbf{127} & \textbf{623} & \textbf{422} & \textbf{1,409} & \textbf{121} & \textbf{9,260} & \textbf{9,260} \\
Mobile & Share (\%) & & 70.82 & 1.37 & 6.73 & 4.56 & 15.22 & 1.31 & 100 & \\
\hline
UAV & Train & 92 & 3,146 & 27 & 36 & 8 & 23 & 10 & 3,250 & 3,177 \\
UAV & Validation & 15 & 566 & 16 & 0 & 0 & 0 & 3 & 585 & 564 \\
UAV & Test & 35 & 1,155 & 26 & 5 & 5 & 11 & 6 & 1,208 & 1,189 \\
\textbf{UAV} & \textbf{Total} & \textbf{142} & \textbf{4,867} & \textbf{69} & \textbf{41} & \textbf{13} & \textbf{34} & \textbf{19} & \textbf{5,043} & \textbf{4,930} \\
UAV & Share (\%) & & 96.51 & 1.37 & 0.81 & 0.26 & 0.67 & 0.38 & 100 & \\
\hline
Combined & Train & 477 & 8,022 & 119 & 434 & 322 & 1,121 & 105 & 10,123 & 10,050 \\
Combined & Validation & 105 & 1,489 & 51 & 153 & 57 & 188 & 21 & 1,959 & 1,938 \\
Combined & Test & 95 & 1,914 & 26 & 77 & 56 & 134 & 14 & 2,221 & 2,202 \\
\textbf{Combined} & \textbf{Total} & \textbf{677} & \textbf{11,425} & \textbf{196} & \textbf{664} & \textbf{435} & \textbf{1,443} & \textbf{140} & \textbf{14,303} & \textbf{14,190} \\
\hline
\multicolumn{2}{|l|}{Released instances} & & 11,314 & 196 & 662 & 435 & 1,443 & 140 & & 14,190 \\
\multicolumn{2}{|l|}{Released share (\%)} & & 79.73 & 1.38 & 4.67 & 3.07 & 10.17 & 0.99 & & 100 \\
\hline
\end{tabular}
\end{table}

\begin{figure}[!htbp]
 \centering
  \includegraphics[width=0.99\textwidth]{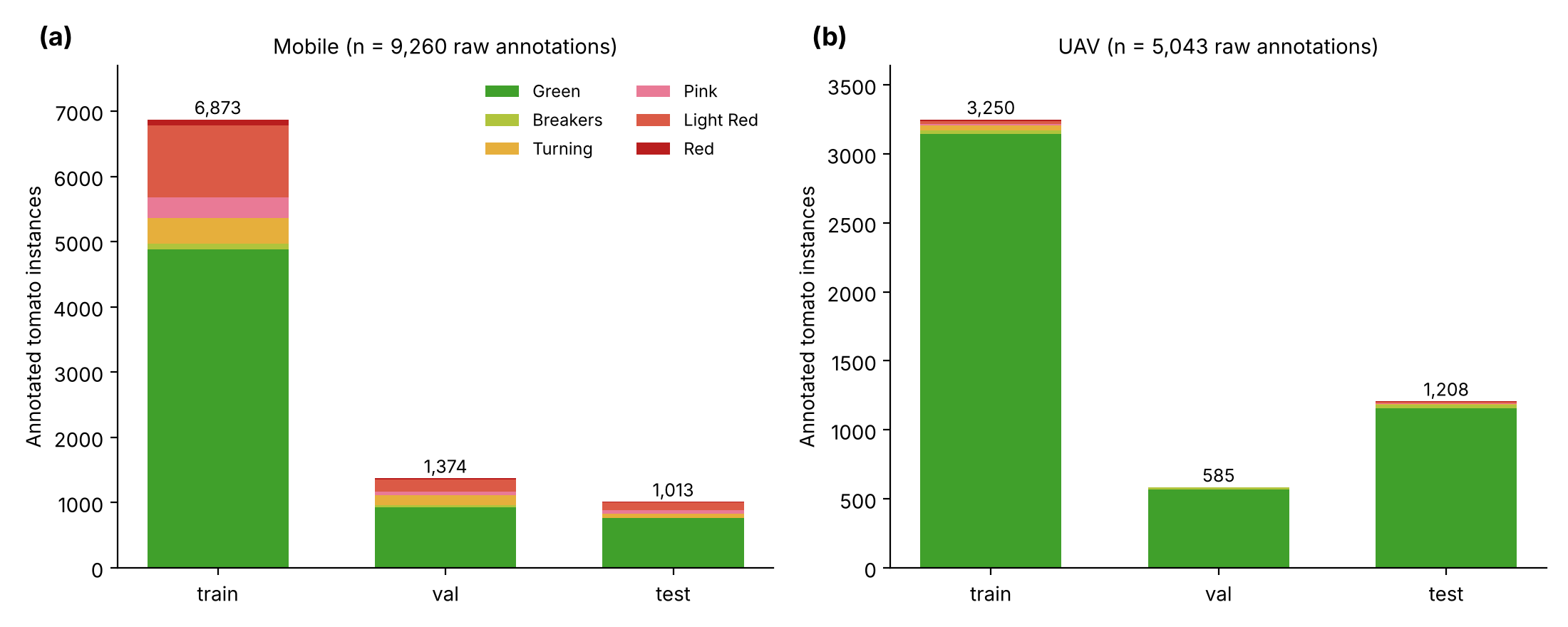}
   \caption{Raw ripeness-stage annotation counts by train, validation and test partition, shown separately for (a) mobile and (b) UAV acquisitions; segment colours follow the class colours of Table~\ref{tab:labels}, and the numbers above the bars are partition totals. Counts include all 14,303 source annotations before the 64~\px{} geometry filter and may include repeated observations of the same fruit across frames.}
   \label{fig:partition}
\end{figure}

The raw class composition varies markedly by modality and partition (Table~\ref{tab:classes}, Figure~\ref{fig:partition}). Mobile images frequently contain several ripeness stages: 6 of 535 contain one stage, 108 contain two and 421 contain at least three. Among UAV images the corresponding counts are 61, 53 and 28 of 142. These co-occurrence counts are based on raw per-image annotations. Using the geometry-filtered instance boxes, 2,137 of 9,260 mobile instances (23.08\%) and 465 of 4,930 UAV instances (9.43\%) touch an image boundary. This is a proxy for possible truncation, not a measurement of foliage occlusion or missing fruit area. Instance size differs by about two orders of magnitude between the sources (Figure~\ref{fig:area}), and the UAV frames contain a larger Green share and more visible tomatoes per image (Figure~\ref{fig:modality}).

\section*{Technical Validation}
\subsection*{Completeness and file integrity}
The preprocessing audit covers all 677 RGB image groups. Every image has six class-specific masks, one overall-fruit mask and one generated semantic map, and no image--mask dimension mismatches were found. Resolution counts are 142 images at 1280 $\times$ 720, 172 at 4320 $\times$ 7680 and 363 at 7680 $\times$ 4320. SHA-256 hashing produced 677 unique image hashes and zero exact duplicate groups.

\subsection*{Mask conversion and annotation audit}
After thresholding, 13,930 pixels belonged to more than one class mask across 5 images; semantic-map generation resolved these overlaps deterministically by assigning the later class in the fixed class order. The union of the six class masks was compared with the overall-fruit mask of each image. The per-image mismatch is the XOR pixel count divided by the overall-fruit foreground pixel count, and images without mismatch are included in the summaries.
\ifmaskfixed
\else
The two products differ on 297 of 535 mobile images and 5 of 142 UAV images (302 of 677). For mobile images the mean, 95th-percentile and maximum per-image mismatch are 0.000515\%, 0.001833\% and 0.047826\%; for UAV images they are 0.311108\%, 0\% (137 of 142 images agree exactly) and 44.154285\%. The pooled XOR difference is 14,844 pixels (0.00088\% of pooled foreground pixels), a pixel-weighted value dominated by the high-resolution mobile frames. The largest discrepancy is in \texttt{dji\_125744\_frame\_001590.jpg}, whose overall-fruit mask contains 13,326 foreground pixels against 19,210 in the class-mask union, leaving 5,884 Green-class pixels absent. This overall-fruit mask is incomplete in version \zenodoVersion{} of the release; the semantic maps, class masks and instance annotations are not affected.
\fi

Raw per-image annotation totals were compared with connected-component counts from thresholded class masks. The mean absolute difference was 15.48 components per image (median 13; maximum 85), and 13 images had equal counts. These measures are not expected to match one to one, because a single polygon can fragment into several components and touching fruit can merge into one component. We manually reviewed 52 images, including random samples and the images with the largest count or mask discrepancies, and found no missing, extra, misclassified or incorrectly shaped instance annotations. This review is a sample and does not establish that every annotation is correct.

\subsection*{Acquisition sessions and per-source composition}
The 677 key frames derive from five recordings, referred to here as acquisition sessions and identified by the filename prefix: three close-range sessions (\texttt{20260416\_123109}, \texttt{20260416\_123330} and \texttt{20260416\_123459}) and two UAV sessions (\texttt{dji\_124858} and \texttt{dji\_125744}). Source, sensor, resolution, orientation, key-frame spacing and ripeness mix coincide with session rather than varying independently (Table~\ref{tab:sessions}). Two of the close-range sessions are entirely landscape, and the third, \texttt{20260416\_123459}, is the only portrait session. Consecutive close-range key frames are typically 10 frame numbers apart, whereas UAV key frames are spaced irregularly (median 50 frame numbers), and 128 of the 142 UAV frames come from a single session.

\begin{figure}[!htbp]
 \centering
  \includegraphics[width=0.99\textwidth]{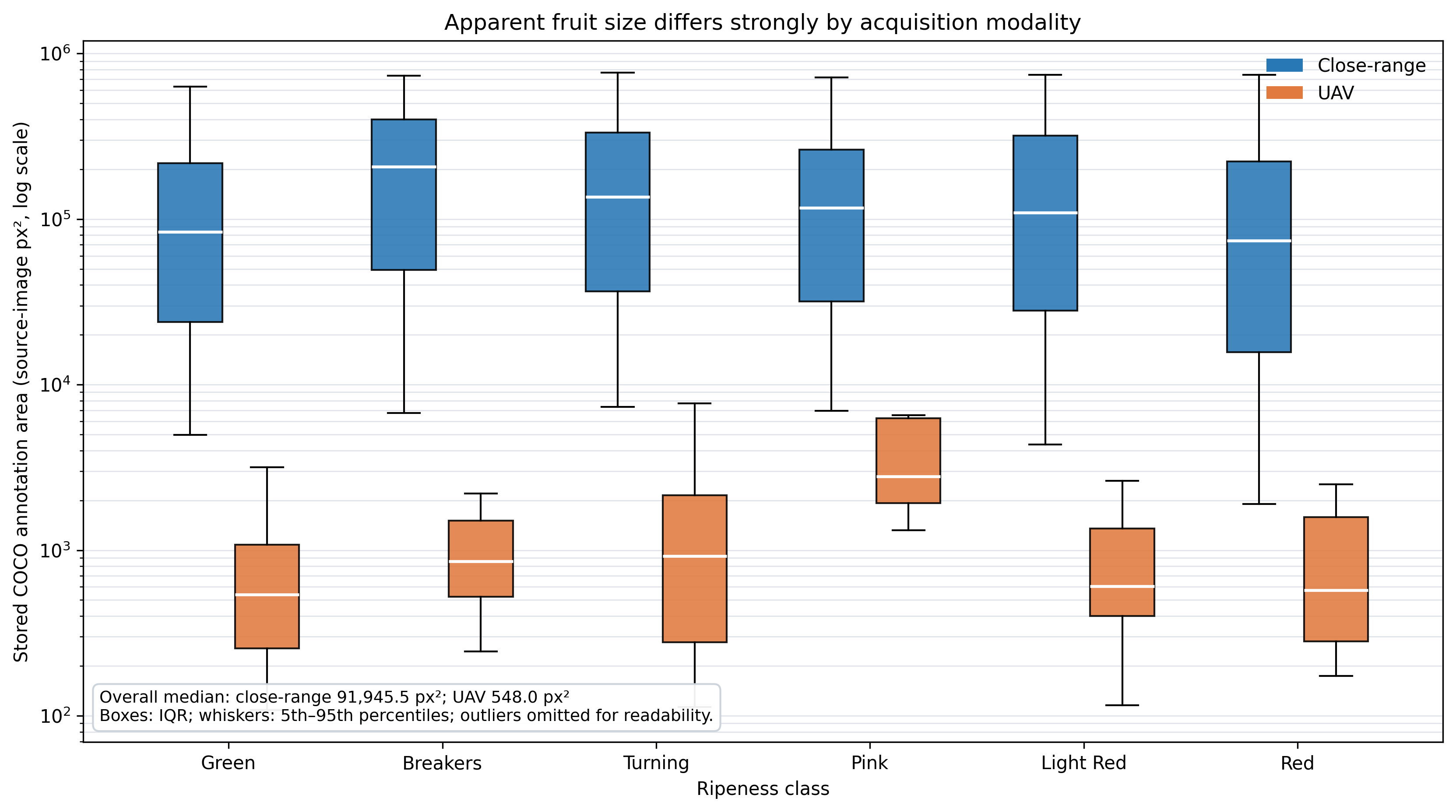}
   \caption{Stored annotation area (source-image px\textsuperscript{2}, logarithmic axis) by ripeness stage for close-range and UAV images. Boxes show the interquartile range with the median as a white line; whiskers extend from the 5th to the 95th percentile and outliers are omitted. Overall medians are 91,945.5 px\textsuperscript{2} for close-range and 548.0 px\textsuperscript{2} for UAV annotations.}
   \label{fig:area}
\end{figure}

\begin{figure}[!ht]
 \centering
  \includegraphics[width=0.99\textwidth]{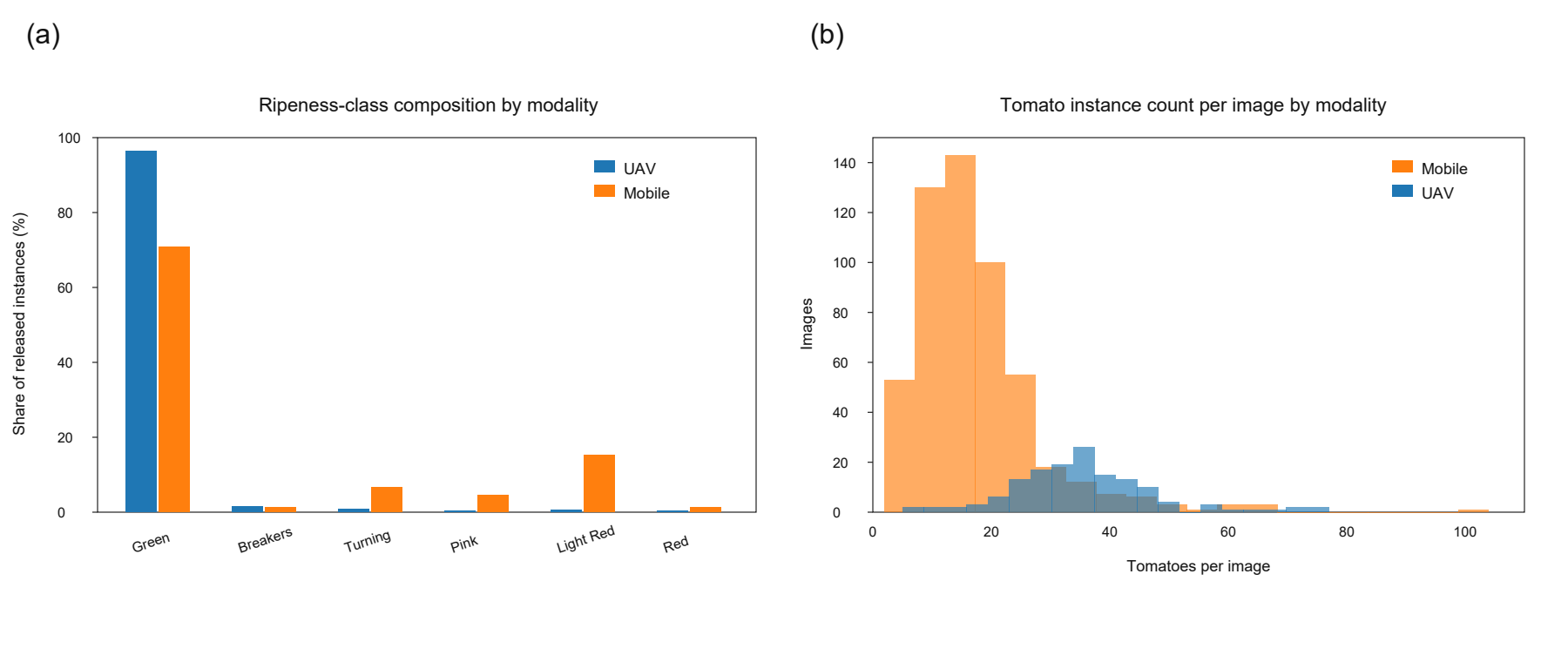}
   \caption{Source-level dataset structure: (a) ripeness-class composition within each acquisition modality and (b) distribution of per-image tomato counts. UAV frames contain a larger Green share and more visible tomatoes per image.}
   \label{fig:modality}
\end{figure}

Ripeness composition is homogeneous within a modality and differs sharply between modalities (Figure~\ref{fig:modality}): Green accounts for 69.6--72.6\% of raw instances in each close-range session and 96.4--97.7\% in each UAV session, and the mean number of visible fruit per image is 14.1--19.7 in the close-range sessions against 35.0--40.1 in the UAV sessions. Fruit scale separates the sources even more strongly (Figure~\ref{fig:area}). The median released bounding box is 463 pixels wide in the close-range subset (median relative width 7.2\% of the image width) and 30 pixels wide in the UAV subset (2.3\%); the median instance area is 91,946~\px{} against 548~\px{}. Only 25 of the 9,260 close-range instances (0.3\%) are smaller than 1,024~\px{}, compared with 3,583 of the 4,930 UAV instances (72.7\%), and all 113 annotations removed by the 64~\px{} filter are UAV instances. After the 768 $\times$ 768 detector resize, the median UAV box spans roughly 18 pixels, whereas a median-sized close-range box spans roughly 46--53 pixels in a landscape frame and 75 pixels in a portrait frame. Annotated fruit covers about 9.5\% of the pixels of a close-range frame on average but only about 3\% of a UAV frame; all 13,930 class-mask overlap pixels occur in five close-range images, 13,888 of them in session \texttt{20260416\_123459}; and the component-count discrepancy reported above is concentrated in the close-range frames (mean absolute difference 18.5 components per image against 4.1 for UAV frames).

The block-grouped split interacts with this structure. Only two sessions supply test images: the 60 close-range test images are the consecutive key frames 309--899 of the portrait session \texttt{20260416\_123459}, occupying two adjacent 300-frame blocks, and the 35 UAV test images come from six blocks of session \texttt{dji\_125744}. Sessions \texttt{20260416\_123109}, \texttt{20260416\_123330} and \texttt{dji\_124858} contribute only to training and validation, and the validation partition within each close-range session is a single block of 30 consecutive key frames. The released-split results therefore measure block-level generalization within one recording per modality, and the close-range test images are portrait frames whereas 303 of the 385 close-range training images are landscape frames. The test partition also distributes the rare stages unevenly across sources: all 26 Breakers test instances are UAV fruit, whereas 72 of the 77 Turning, 51 of the 56 Pink and 123 of the 134 Light Red test instances are close-range fruit, and the 14 Red instances divide 8 to 6. Source-specific test metrics, which the release supports through the source field of the manifests, should therefore accompany any pooled result (see Usage Notes).

\begin{table}[!htbp]
\centering
\caption{Per-session acquisition structure, annotation composition, fruit scale, mask statistics and split membership. Values are from released image and instance manifests. Raw instances are visible-fruit counting targets; released instances are geometry-filtered. Session identifiers are filename prefixes.}\label{tab:sessions}
\small
\setlength{\tabcolsep}{3.5pt}
\renewcommand{\arraystretch}{1.08}
\begin{tabular}{|L{3.0cm}|C{1.75cm}|C{1.75cm}|C{1.75cm}|C{1.75cm}|C{1.75cm}|}
\hline
\hdr \textbf{Measure} & \multicolumn{3}{c|}{\bfseries Close-range (Galaxy S25 FE)} & \multicolumn{2}{c|}{\bfseries UAV (DJI Mini 2 SE)} \\
\hline
\hdr \textbf{Session} & \textbf{20260416\_123109} & \textbf{20260416\_123330} & \textbf{20260416\_123459} & \textbf{dji\_124858} & \textbf{dji\_125744} \\
\hline
Capture date & 16 Apr 2026 & 16 Apr 2026 & 16 Apr 2026 & 29 Jan 2026 & 29 Jan 2026 \\
\hline
Resolution (orientation) & 7680$\times$4320 (landscape) & 7680$\times$4320 (landscape) & 4320$\times$7680 (portrait) & 1280$\times$720 & 1280$\times$720 \\
\hline
Key frames (train/val/test) & 211 (181/30/0) & 152 (122/30/0) & 172 (82/30/60) & 14 (10/4/0) & 128 (82/11/35) \\
\hline
Frame range; median interval & 9--2,109; 10 & 3--1,563; 10 & 9--1,778; 10 & 430--1,910; 50 & 210--7,670; 50 \\
\hline
Blocks (w/ test) & 8 (0) & 6 (0) & 6 (2) & 5 (0) & 25 (6) \\
\hline
Adjacent pairs crossing partition & 2 of 210 & 2 of 151 & 4 of 171 & 4 of 13 & 15 of 127 \\
\hline
Raw instances & 3,740 & 2,139 & 3,381 & 562 & 4,481 \\
\hline
Released (removed) & 3,740 (0) & 2,139 (0) & 3,381 (0) & 516 (46) & 4,414 (67) \\
\hline
Visible fruit/image, mean $\pm$ SD & 17.7 $\pm$ 10.8 & 14.1 $\pm$ 8.6 & 19.7 $\pm$ 10.7 & 40.1 $\pm$ 14.2 & 35.0 $\pm$ 12.1 \\
\hline
Green share (\%) & 69.6 & 70.2 & 72.6 & 97.7 & 96.4 \\
\hline
Breakers / Turning / Pink / & 33/255/168/ & 40/111/106/ & 54/257/148/ & 8/0/0/0/5 & 61/41/13/ \\
Light Red / Red (n) & 607/73 & 358/23 & 444/25 & & 34/14 \\
\hline
Median box width (px / \% image) & 463 (6.0\%) & 530 (6.9\%) & 420 (9.7\%) & 21 (1.6\%) & 32 (2.5\%) \\
\hline
Median area (\px{}) & 83,726 & 111,380 & 87,051 & 296 & 592 \\
\hline
Instances $<$1,024 \px{} & 10 (0.3\%) & 4 (0.2\%) & 11 (0.3\%) & 478 (92.6\%) & 3,105 (70.3\%) \\
\hline
Foreground share (\%) & 10.2 & 8.4 & 9.5 & 1.3 & 3.1 \\
\hline
Class-mask overlap (px / images) & 40 (2) & 2 (1) & 13,888 (2) & 0 (0) & 0 (0) \\
\hline
Mean $|$mask components $-$ raw count$|$ & 17.7 & 16.2 & 21.6 & 7.4 & 3.7 \\
\hline
Test counting target & -- & -- & 1,013 & -- & 1,208 \\
\hline
Test Breakers/Red & -- & -- & 0/8 & -- & 26/6 \\
\hline
\end{tabular}
\end{table}

\subsection*{Split integrity and domain-shift sensitivity}
Perceptual similarity screening used a 64-bit 8 $\times$ 8 grayscale average hash with Hamming distance $\leq$4. Eighty-nine image pairs were flagged: 1 within the close-range subset, 87 within the UAV subset and 1 cross-modality pair. These are similarity flags rather than duplicate determinations; exact SHA-256 duplicates remain zero. Of these, 38 pairs cross a partition boundary, including one pair at Hamming distance 0 between a training and a test image (\texttt{dji\_125744\_frame\_007110} and \texttt{dji\_125744\_frame\_007230}, 120 frame numbers apart). Near-duplicate views therefore exist across partitions for some images, and the reference results should be read with this in mind. Among 672 adjacent same-session frame pairs, 27 (4.02\%) cross a partition boundary; all such crossings occur at 300-frame block boundaries, and no block is shared across partitions. Grouping therefore reduces but does not eliminate possible temporal leakage.

We also ran sensitivity tests to see how the models perform when the test images differ from the training images: holding out an entire UAV acquisition session, holding out one close-range session, and training on one imaging modality while testing on the other (Table~\ref{tab:sensitivity}). These are supporting stress tests rather than alternative benchmarks, and the sensitivity values are single seed-42 runs. The UAV-session test contains 4,414 crops from the 128 UAV images of session \texttt{dji\_125744}; the only UAV images left for training are the 14 images (516 crops) of session \texttt{dji\_124858}, so this setting is effectively cross-modality and the effect of session change cannot be separated from the effect of modality change. The close-range held-out test contains 2,139 crops from the 152 images of session \texttt{20260416\_123330} and represents one held-out session rather than an average across folds. The close-range-to-UAV test uses all 4,930 released UAV crops (142 images), and the UAV-to-close-range test uses all 9,260 close-range crops (535 images). Raw accuracy is reported because the Green-dominated UAV test sets inflate it despite poorer macro-F1 and balanced accuracy. The declines in macro-F1, counting R\textsuperscript{2}, segmentation mIoU and detection AP show that the released split is materially easier than unseen-session or cross-modality evaluation, and the close-range held-out-session result shows that part of the gap remains when modality is held constant.

\begin{table}[!ht]
\centering
\caption{Sensitivity of the reference tasks to session isolation and cross-modality transfer. Released-split values are three-run mean $\pm$ SD; all other values are single seed-42 runs. Balanced accuracy is the mean recall over the six ripeness classes, all of which are present in each test set.}\label{tab:sensitivity}
\scriptsize
\setlength{\tabcolsep}{3pt}
\begin{tabular}{|L{2.8cm}|L{1.9cm}|C{1.45cm}|C{1.55cm}|C{1.45cm}|C{1.6cm}|C{1.85cm}|C{1.6cm}|}
\hline
\hdr \textbf{Evaluation setting} & \textbf{Test domain} & \textbf{Accuracy} & \textbf{Balanced accuracy} & \textbf{Macro-F1} & \textbf{Counting R\textsuperscript{2}} & \textbf{Segmentation mIoU} & \textbf{Detection AP@0.50} \\
\hline
Released block-grouped split & Mixed & 0.9305 $\pm$ 0.0031 & 0.5807 $\pm$ 0.0191 & 0.5813 $\pm$ 0.0116 & 0.329 $\pm$ 0.230 & 0.3844 $\pm$ 0.0209 & 0.3839 $\pm$ 0.0357 \\
\hline
UAV session held out & UAV session & 0.9717 & 0.4857 & 0.4826 & $-$3.018 & 0.2655 & 0.2467 \\
\hline
Close-range session held out & Close-range session & 0.8495 & 0.4109 & 0.4167 & $-$0.032 & 0.3538 & 0.2906 \\
\hline
Train close-range, test UAV & UAV & 0.9714 & 0.3903 & 0.3933 & $-$2.518 & 0.1563 & 0.1973 \\
\hline
Train UAV, test close-range & Close-range & 0.7156 & 0.3077 & 0.2921 & $-$2.436 & 0.1209 & 0.0592 \\
\hline
\end{tabular}
\end{table}

\subsection*{Image quality screening}
\begin{figure}[!htbp]
 \centering
  \includegraphics[width=0.99\textwidth]{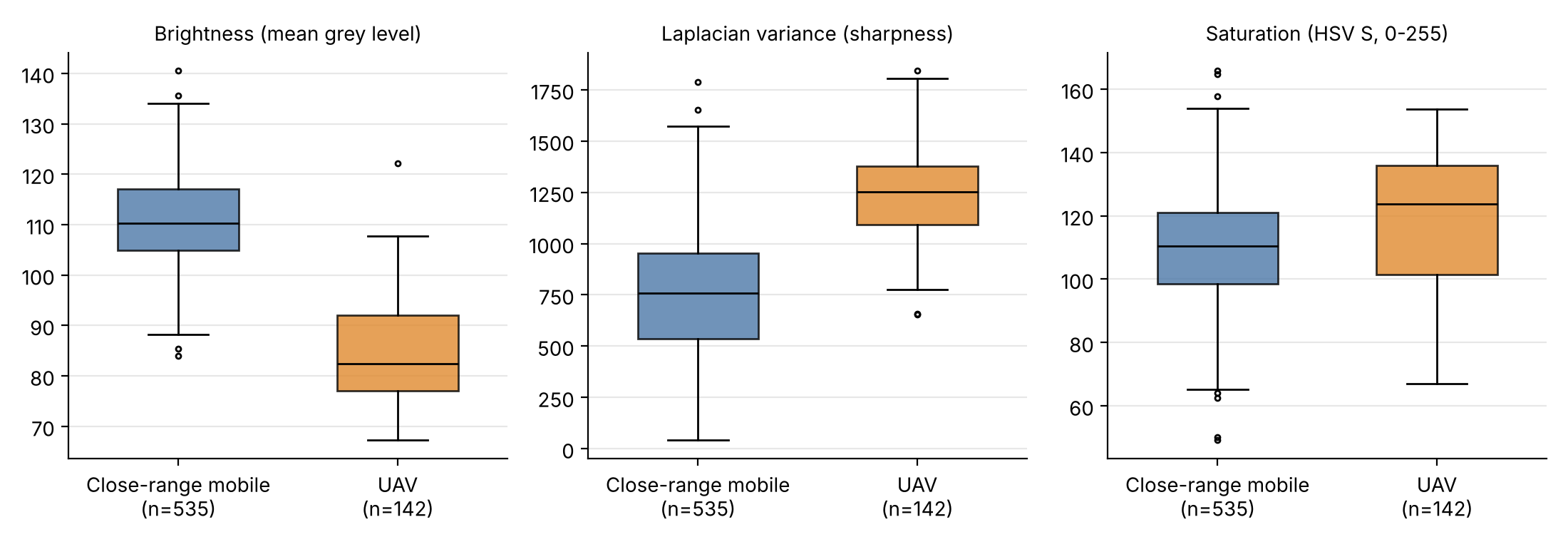}
   \caption{Image quality distributions for brightness, Laplacian sharpness variance and saturation, shown separately for the 535 close-range mobile and 142 UAV images.}
   \label{fig:quality}
\end{figure}

Brightness, saturation and sharpness were measured on orientation-neutral copies resized to a width of 512 pixels. For mobile images ($n=535$) mean brightness was $111.17 \pm 9.10$, mean saturation $109.92 \pm 17.77$ and mean Laplacian variance $750.87 \pm 292.13$. For UAV images ($n=142$) the corresponding values were $84.75 \pm 10.26$, $117.67 \pm 22.04$ and $1{,}240.24 \pm 217.00$ (mean $\pm$ population standard deviation). Their distributions are shown in Figure~\ref{fig:quality}. These measures are descriptive image-quality screens, not calibrated measures of optical sharpness or fruit colour.

\paragraph{Ripeness-class colour characteristics.} To characterize colour differences between acquisition modalities, hue, saturation and value were measured within annotated tomato regions for each of the six ripeness stages. Across all six classes, UAV images showed higher median saturation than mobile images (0.77--0.86 versus 0.69--0.75). Circular mean hue also differed by modality, particularly for Green (74.9$^{\circ}$ versus 66.8$^{\circ}$) and Light Red (39.4$^{\circ}$ versus 31.8$^{\circ}$), with UAV values reported first. These differences are descriptive rather than calibrated colour measurements. Because the cameras were not colour-calibrated, acquisition conditions differed, and rare UAV ripeness stages had limited image support, the observed differences cannot be attributed solely to camera processing.
\subsection*{Reference baselines and uncertainty}
The reference baselines demonstrate that the release can be consumed for classification (ConvNeXt V2-T) \cite{ref9}, semantic segmentation (ConvNeXt V2-T with an FPN decoder) \cite{ref9,ref10}, counting (ConvNeXt V2-T regression) \cite{ref9} and detection (Faster R-CNN ResNet-50 FPN v2) \cite{ref10,ref11,ref15}. They are technical validation rather than state-of-the-art claims. ConvNeXt V2-T provides a modern convolutional reference with available pretrained weights and a compact backbone that can be reused for classification, regression and dense prediction \cite{ref9}; the FPN combines multiscale features, which is relevant to the fruit-scale differences between mobile and UAV views \cite{ref10}; and Faster R-CNN supplies an established two-stage reference whose torchvision v2 implementation allows repeatable comparison \cite{ref11,ref15}. Each of the four canonical baselines was repeated three times with nominal seeds 42, 43 and 44 on the released split (12 runs in total). The training pipeline is not bitwise reproducible even at a fixed seed, because cuDNN benchmarking and mixed-precision training are enabled without deterministic algorithms, so the standard deviations reported here represent general training variability, not variance attributable only to the seed.

Training and evaluation used one NVIDIA GeForce RTX 4090 GPU (24 GB; CUDA device cuda:0) on a workstation that contains two RTX 4090 cards and an Intel Core i9-14900KF CPU (24 cores, 32 logical processors). The repeated canonical runs used Windows 11 Pro, Python 3.14.5, PyTorch 2.13.0+cu126, torchvision 0.28.0+cu126, timm 1.0.28, CUDA 12.6 and cuDNN 9.10.2.

Test-set sampling uncertainty was quantified separately by bootstrapping the fixed test images with replacement (2,000 resamples) and recomputing each metric (Table~\ref{tab:baselines}). The bootstrap intervals condition on one fitted seed-42 model and do not include variability from retraining, and image-level resampling does not fully account for temporal dependence among frames. For visible-fruit counting the three runs gave R\textsuperscript{2} of 0.534, 0.372 and 0.081 (MAE 6.48, 7.61 and 8.51), so training variability exceeded the sampling uncertainty of the seed-42 model: the interval [0.402, 0.647] contains neither the three-run mean of 0.329 nor the other two runs. The Red-class segmentation interval is included because the test set contains only 14 Red instances.

\begin{table}[!htbp]
\centering
\caption{Repeated-run estimates and bootstrap confidence intervals for the reference baselines. Standard deviations describe training-run variability; the point estimate and 95\% interval describe sampling uncertainty of the seed-42 run over the fixed test set. For segmentation, the saved seed-42 evaluation gives foreground mIoU 0.3871 and Red IoU 0.0227 (reported per class in the segmentation results below); the bootstrap point estimates come from a separate single-image, full-precision inference pass of the same checkpoint, whereas the saved evaluation used batches of four with mixed precision, and the two differ in the fourth decimal for that reason.}\label{tab:baselines}
\small
\begin{tabular}{|L{2.7cm}|L{2.9cm}|C{2.9cm}|C{2.4cm}|C{2.8cm}|}
\hline
\hdr \textbf{Task} & \textbf{Metric} & \textbf{Three-run mean $\pm$ SD} & \textbf{Seed 42 (bootstrap point estimate)} & \textbf{Bootstrap 95\% CI} \\
\hline
Classification & Macro-F1 & 0.5813 $\pm$ 0.0116 & 0.5685 & [0.5082, 0.6240] \\
\hline
Segmentation & Foreground mIoU & 0.3844 $\pm$ 0.0209 & 0.3872 & [0.3462, 0.4339] \\
\hline
Segmentation & Red IoU & -- & 0.0229 & [0.0000, 0.0726] \\
\hline
Counting (visible fruit) & MAE & 7.53 $\pm$ 1.02 & 6.48 & [5.22, 7.88] \\
\hline
Counting (visible fruit) & R\textsuperscript{2} & 0.329 $\pm$ 0.230 & 0.534 & [0.402, 0.647] \\
\hline
Detection & AP@0.50 & 0.3839 $\pm$ 0.0357 & 0.3969 & [0.3504, 0.4528] \\
\hline
Detection & mAP@0.50:0.95 & 0.2507 $\pm$ 0.0226 & 0.2502 & [0.2201, 0.2868] \\
\hline
\end{tabular}
\end{table}

\subsection*{Image-level counting target}
\begin{figure}[h!]
 \centering
 \includegraphics[width=0.99\textwidth]{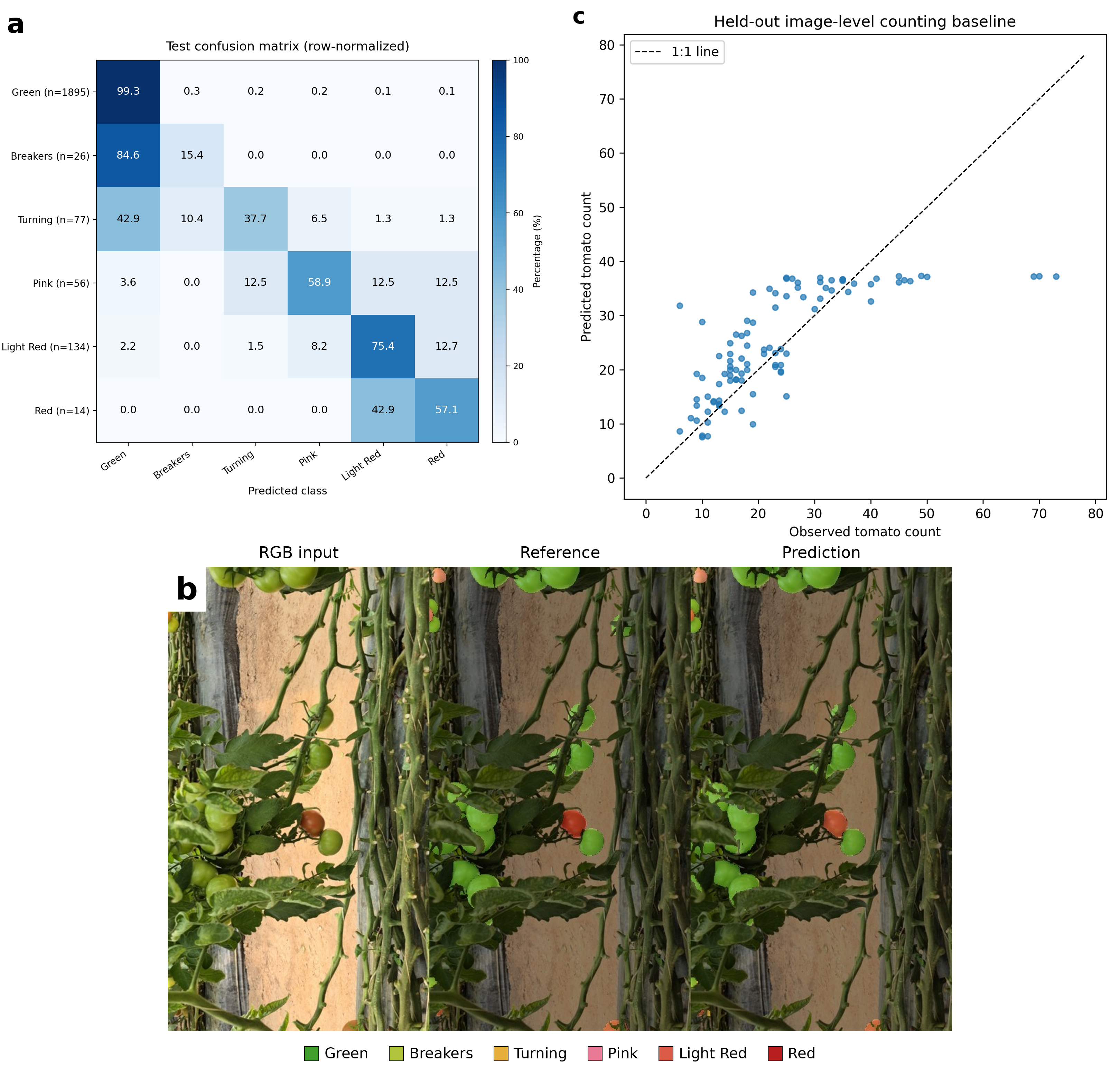}
 \caption{Reference baseline results from the repeated seed-42 runs.
 (a) Classification: row-normalized test confusion matrix. Values are
 percentages of instances in each true class, with class supports shown
 beside the row labels. (b) Semantic segmentation on a held-out image; from left to right:
 RGB input, reference labels overlaid on the image, and predicted labels
 overlaid on the image. Overlay colours follow the release mask colours
 in Table~\ref{tab:labels} (Green, Breakers, Turning, Pink, Light Red and Red). (c) Visible-fruit
 counting: observed versus predicted counts on the 95 test images; the
 dashed diagonal indicates perfect agreement.}
 \label{fig:baselines}
\end{figure}

The image-level counting benchmark uses one target definition: the raw visible-fruit Total recorded in \texttt{metadata/image\_manifest.csv}. This target includes every manually annotated visible tomato and sums to 2,221 tomatoes across the 95 test images. The $<$64~\px{} threshold is applied only to tasks that need reliable instance geometry; it does not remove a visible fruit from the image-level count. The value 2,202 is therefore the geometry-filtered test instance population used by classification and detection, not a second counting ground truth; the 19 small Green UAV annotations account for the difference. All counting metrics, confidence intervals, the train-mean baseline, the detection-based counting comparison and the counting panel of Figure~\ref{fig:baselines} are evaluated against the same 2,221-target definition.

Across three ConvNeXtV2-T \cite{ref9} regression runs, MAE was $7.53 \pm 1.02$ tomatoes, RMSE $10.97 \pm 1.88$, R\textsuperscript{2} $0.329 \pm 0.230$ and MAPE $37.03\% \pm 3.03$ percentage points (Table~\ref{tab:alternatives}). A constant predictor equal to the mean count of the 477 training images achieved MAE 9.81, RMSE 13.69, R\textsuperscript{2} $-0.025$ and MAPE 49.03\%; all three trained regression runs outperformed it, although the margin varied.

\subsection*{Alternative architecture references}
Alternative models were evaluated to show that the release is not tied to one architecture family. Ultralytics YOLO11s \cite{ref12} in a single run gives a stronger detection-based counting result against the same visible-fruit target, whereas a single-run ResNet-50 \cite{ref16} classifier does not improve on the canonical ConvNeXtV2-T three-run mean (Table~\ref{tab:alternatives}). These comparisons are architecture references rather than exhaustive model-selection studies. YOLO11s was trained at image size 1024 on device 0 with seed 42 for a configured 100 epochs; early stopping (patience 20) ended training at epoch 69, and the best checkpoint was used for the held-out evaluation. Training used Ultralytics 8.4.115 \cite{ref12}. YOLO11s detection AP is not compared with Faster R-CNN because the two were evaluated with different AP implementations and input scaling.

\begin{table}[!htbp]
\centering
\caption{Image-level counting results on the raw visible-fruit target (2,221 tomatoes on the 95-image test set) and alternative architecture references on the same released split. Canonical values are three-run means; alternative models are single runs.}\label{tab:alternatives}
\small
\begin{tabular}{|L{2.2cm}|L{4.7cm}|L{2.5cm}|L{4.9cm}|}
\hline
\hdr \textbf{Task} & \textbf{Model and protocol} & \textbf{Metric} & \textbf{Value} \\
\hline
Counting & ConvNeXtV2-T, three-run mean $\pm$ SD & MAE / R\textsuperscript{2} / MAPE & 7.53 $\pm$ 1.02 / 0.329 $\pm$ 0.230 / 37.03\% $\pm$ 3.03 pp \\
\hline
Counting & ConvNeXtV2-T, seed 42 & MAE / R\textsuperscript{2} / MAPE & 6.48 / 0.534 / 33.91\% \\
\hline
Counting & Train-mean constant (no training) & MAE / R\textsuperscript{2} / MAPE & 9.81 / $-$0.025 / 49.03\% \\
\hline
Counting & YOLO11s detection-based counting, 1 run, confidence 0.25 & MAE / R\textsuperscript{2} / MAPE & 4.78 / 0.756 / 22.37\% \\
\hline
Classification & ResNet-50, 1 run (ConvNeXtV2-T three-run: 0.5813 $\pm$ 0.0116) & Macro-F1 & 0.5425 \\
\hline
\end{tabular}
\end{table}

\subsection*{Ripeness classification}
The canonical classifier uses convnextv2\_tiny.fcmae\_ft\_in22k\_in1k \cite{ref9} with a class-balanced sampler, no class-weighted loss and a learning rate of $1 \times 10^{-4}$. Across three runs, accuracy was $0.9305 \pm 0.0031$ (individual runs 0.9342, 0.9287 and 0.9287), macro-F1 $0.5813 \pm 0.0116$, weighted-F1 $0.9293 \pm 0.0017$ and balanced accuracy $0.5807 \pm 0.0191$. The per-class values in Table~\ref{tab:perclass} are from the repeated seed-42 run used in the three-run summary, whose saved predictions give macro-F1 0.5685. Breakers and Red have only 26 and 14 held-out instances, so their per-class values are descriptive rather than stable estimates.

\subsection*{Semantic segmentation}
Semantic segmentation uses an FPN decoder \cite{ref10} with a ConvNeXt V2-T \cite{ref9} backbone. Across three runs, foreground mIoU was $0.3844 \pm 0.0209$, all-class mIoU $0.4711 \pm 0.0179$, foreground Dice $0.4945 \pm 0.0338$ and pixel accuracy $0.9852 \pm 0.0004$. Pixel accuracy is dominated by background and should not be interpreted in isolation. The per-class values in Table~\ref{tab:perclass} are from the archived repeated seed-42 run (20260810\_182949). The rare Breakers and Red results are low-support descriptive values.

\begin{table}[!htbp]
\centering
\caption{Per-class results from the repeated seed-42 runs: classification precision, recall, F1 and support on the 2,202 geometry-filtered test instances, and semantic-segmentation IoU and Dice (archived run 20260810\_182949).}\label{tab:perclass}
\small
\begin{tabular}{|L{2.5cm}|C{1.7cm}|C{1.7cm}|C{1.7cm}|C{1.7cm}|C{1.7cm}|C{1.7cm}|}
\hline
\hdr \textbf{Class} & \textbf{Precision} & \textbf{Recall} & \textbf{F1-score} & \textbf{Support} & \textbf{IoU} & \textbf{Dice} \\
\hline
Background & -- & -- & -- & -- & 0.9914 & 0.9957 \\
\hline
Green & 0.9691 & 0.9931 & 0.9810 & 1,895 & 0.8108 & 0.8955 \\
\hline
Breakers & 0.2353 & 0.1538 & 0.1860 & 26 & 0.0935 & 0.1709 \\
\hline
Turning & 0.7073 & 0.3766 & 0.4915 & 77 & 0.4147 & 0.5863 \\
\hline
Pink & 0.6346 & 0.5893 & 0.6111 & 56 & 0.3170 & 0.4815 \\
\hline
Light Red & 0.8707 & 0.7537 & 0.8080 & 134 & 0.6640 & 0.7981 \\
\hline
Red & 0.2353 & 0.5714 & 0.3333 & 14 & 0.0227 & 0.0444 \\
\hline
Macro average & 0.6087 & 0.5730 & 0.5685 & 2,202 & -- & -- \\
\hline
Weighted average & 0.9321 & 0.9342 & 0.9304 & 2,202 & -- & -- \\
\hline
\end{tabular}
\end{table}

\subsection*{Object detection}
The canonical detector is the torchvision Faster R-CNN ResNet-50 FPN v2 \cite{ref10,ref11,ref15}. Predictions below confidence 0.25 are discarded. Bounding-box AP is evaluated with the project's custom precision-envelope implementation at IoU thresholds from 0.50 to 0.95 in steps of 0.05; comparisons with other evaluators require an explicitly matched evaluation protocol. Across three runs, AP@0.50 was $0.3839 \pm 0.0357$, mAP@0.50:0.95 $0.2507 \pm 0.0226$, precision $0.5835 \pm 0.0321$, recall $0.6332 \pm 0.0139$ and F1 $0.6072 \pm 0.0220$. The class-specific results (Table~\ref{tab:perclassdet}) use the original seed-42 reference run. Breakers and Red AP values are descriptive because the test set contains only 26 and 14 instances, respectively.

\begin{table}[!htbp]
\centering
\caption{Per-class held-out detection results from the original seed-42 reference run under the custom AP protocol.}\label{tab:perclassdet}
\small
\begin{tabular}{|C{2.6cm}|C{2.2cm}|C{2.6cm}|C{2.0cm}|C{2.0cm}|C{1.8cm}|}
\hline
\hdr \textbf{Class} & \textbf{AP@0.50} & \textbf{AP@0.50:0.95} & \textbf{TP@0.50} & \textbf{FP@0.50} & \textbf{GT} \\
\hline
Green & 0.6049 & 0.3398 & 1,253 & 802 & 1,895 \\
\hline
Breakers & 0.0832 & 0.0447 & 6 & 24 & 26 \\
\hline
Turning & 0.4982 & 0.4017 & 45 & 43 & 77 \\
\hline
Pink & 0.5402 & 0.4247 & 36 & 34 & 56 \\
\hline
Light Red & 0.6524 & 0.3992 & 108 & 105 & 134 \\
\hline
Red & 0.0179 & 0.0143 & 1 & 5 & 14 \\
\hline
\end{tabular}
\end{table}

\section*{Usage Notes}
For ripeness classification, use the instance crops listed in \texttt{metadata/classification\_crops.csv} with class indices 0--5 in the order Green, Breakers, Turning, Pink, Light Red and Red. For semantic segmentation, pair RGB images with \texttt{dataset/masks\_semantic/}; semantic values are 0 for background and 1--6 for the ripeness classes, and no 255 ignore value is present. Class-specific binary masks are available under \texttt{dataset/masks\_binary/}. For object detection, use the JSON or YOLO exports of the geometry-filtered instance set; reproduction of the Faster R-CNN results requires the custom AP implementation and the confidence and IoU thresholds described above. For image-level counting, use the raw per-image Total field in \texttt{metadata/image\_manifest.csv}, which is the sole counting target and intentionally includes every manually annotated visible fruit; the 14,190-instance filter is specific to geometry-dependent products.

The recommended split is supplied for direct benchmark comparison. New splits should preserve temporal grouping and report any residual adjacent-frame cross-split rate. The supplied split is not session-held-out. The filename prefix identifies the acquisition session (\texttt{20260416\_123109}, \texttt{20260416\_123330} and \texttt{20260416\_123459} for close-range frames; \texttt{dji\_124858} and \texttt{dji\_125744} for UAV frames), and the source and modality fields of the manifests identify the acquisition source of every image and instance. Because the released test partition contains one session per modality (60 portrait close-range frames and 35 UAV frames), close-range and UAV test metrics should be reported separately alongside the pooled value; the corresponding counting targets are 1,013 and 1,208 visible fruit. Session-held-out protocols can be reconstructed from the filename prefixes, but results on sessions \texttt{20260416\_123109}, \texttt{20260416\_123330} and \texttt{dji\_124858} cannot be obtained from the released split because these sessions contain no test images. Per-class results on the released split are also source specific: the Breakers test support lies entirely in UAV frames, and the Turning, Pink and Light Red support almost entirely in close-range frames (Table~\ref{tab:sessions}). Cross-modality studies should report source-specific results and should not treat modality as an isolated camera variable, because resolution, fruit scale, class distribution and training-set size differ simultaneously.

The following limitations should be considered when the data are reused. (i) The dataset is class imbalanced: Green represents 79.73\% of released instances, while Red and Breakers account for 0.99\% and 1.38\%, and the test set contains only 14 Red and 26 Breakers instances, so per-class results for these stages should not be treated as stable benchmarks. (ii) The test partition draws on only two of the five sessions, and additional session and cross-modality tests serve as sensitivity checks rather than as evidence of generalization to unseen sessions or imaging conditions. (iii) Adjacent frames across 27 block boundaries (4.02\% of adjacent same-session pairs) remain visually similar, and 38 of the 89 hash-similarity-flagged image pairs span partitions, one of them at Hamming distance 0. (iv) The annotations are visible-fruit observations: the same fruit can appear in several frames, no cross-frame identity tracking was performed, and the number of unique physical tomatoes is unknown. (v) Only visible fruit regions were annotated and no occlusion or visibility labels are provided; the \texttt{occluded} attribute of the source JSON exports is false for every annotation and carries no information, and the boundary-contact statistic is only a truncation proxy. (vi) Ripeness labels are based on visible colour, no colour reference or radiometric calibration was recorded, and the two cameras process colour differently, so colour differences between modalities may reflect illumination and camera processing as well as fruit ripeness. (vii) The two sources differ in resolution, fruit scale, class composition and capture date (29 January versus 16 April 2026, 11 weeks apart), so cross-modality results are domain-shift tests rather than controlled viewpoint comparisons, and the Faster R-CNN baseline uses a square resize that removes the original aspect ratio. (viii) AerialYield-T2M provides visible-fruit counts rather than calibrated yield measurements, and model outputs should be interpreted as visible-fruit count estimates rather than agronomic yield predictions.

Future releases will extend the dataset to additional greenhouses, growing seasons and tomato varieties, and will improve the balance of ripeness stages by recording around harvest peaks and selecting more frames containing Breakers, Turning, Pink and Red fruit.

\section*{Data Availability}
The AerialYield-T2M dataset described in this article is publicly available from Zenodo \cite{ref18} at \zenodoLink{}. The record contains the 677 RGB greenhouse tomato images, annotation products, image- and instance-level metadata, recommended train/validation/test split files, JSON and YOLO detection exports, validation reports, figures and checksum files described in this article. The dataset is licensed under the Creative Commons Attribution 4.0 International (CC BY 4.0) license. Users should cite both this article and the Zenodo dataset record when using the data.

\section*{Code Availability}
Preprocessing, release-generation and technical-validation code is available at \url{https://github.com/afeefaaazam03/Tomato_dataset}.

\section*{Acknowledgements}
We thank Silal Food and Technology LLC for access to the Innovation Oasis greenhouse at Al Ain Farms, the annotation and quality-control teams for preparing the annotations, and the Silal agronomist who reviewed the ripeness labels.

\section*{Author Contributions}
A.A., I.I.G., and M.O.: Conceptualization, Methodology, Software, Data Curation, Investigation, Writing. M.O., I.H. and Y.A.: Supervision, Writing -- Reviewing and Editing, Project Administration. B.B.: Writing -- Reviewing and Editing.

\section*{Competing Interests}
B.B. is employed by Silal Food and Technology LLC, which funded this research and operates the greenhouse in which the data were collected and whose quality standard guide was used for ripeness annotation. The other authors declare no competing interests.

\section*{Funding}
This research was funded by Silal Food and Technology LLC through Khalifa University of Science and Technology under the project ``Silal: Smart AgriTech Drone for Automated Yield Estimation and Fruit Ripeness Analysis Using Advanced AI-Powered Precision Agriculture Techniques'' (Project ID KU-EXT-2025-8475000025).

\end{document}